\documentclass{article}
\usepackage[T1]{fontenc}
\usepackage[letterpaper,top=2.2cm,bottom=2.2cm,left=2.2cm,right=2.2cm]{geometry}
\usepackage{amssymb,amsmath,bm}
\usepackage{xcolor}
\usepackage{siunitx}
\usepackage{booktabs}
\usepackage{graphicx}
\usepackage{enumitem}
\usepackage{authblk}
\usepackage{caption}
\usepackage[section]{placeins}

\usepackage[numbers,sort&compress]{natbib}
\usepackage[colorlinks=true,linkcolor=black,citecolor=blue!50!black,urlcolor=blue!50!black]{hyperref}
\setlist{nosep,leftmargin=*}
\newcommand{\vect}[1]{\bm{#1}}
\title{\textbf{Obstacle-Aware Quadruped Dribbling with Timed-Path Planning Among Moving Obstacles}}
\author[]{Trishit Mondal and Ameya D. Jagtap\thanks{Corresponding author: Ameya D. Jagtap (ajagtap@wpi.edu, ameyadjagtap@gmail.com)}}
\affil[]{\textit{\small{Aerospace Engineering Department, Worcester Polytechnic Institute, Worcester, MA 01609, USA.}}}
\date{}


\newif\ifshowcomments\showcommentstrue  % \showcommentsfalse hides the reviewer comments

\usepackage{dsfont}  % added: indicator symbol \mathds{1}

\begin{document}
\maketitle

\begin{abstract}
Legged robots that share space with people must cross difficult terrain, keep clear of moving objects and, in some tasks, carry an object along as they walk. Here we show that a single learned planner can serve two such skills on a quadruped: navigating obstacle courses and dribbling a soccer ball through them. The planner is a transformer that reads a short memory of onboard observations (terrain, surrounding moving objects, and the robot's own state) and outputs a timed path that specifies where to go and how fast. For navigation, a follower policy executes the path by acting in the latent space of a motion variational autoencoder trained on a gait library, which keeps every movement natural. For dribbling, a separate policy moves the ball along the path. Moving objects are perceived without object classes, through learned segmentation of moving points, Kalman tracking and a map of safe walking velocities. The planner is trained by imitating a privileged planner and then refined with reinforcement learning, and every deployed component uses onboard inputs. In simulation, the controller crosses various obstacle courses, including static barriers, moving walls, rolling balls, and pedestrians (in the form of moving cylinders), and delivers soccer balls along them. Most failures occur in contact with a moving obstacle, identifying the anticipation of moving obstacles as the main open challenge.
\end{abstract}


\begin{figure}[!h]
\centering
\includegraphics[width=\textwidth]{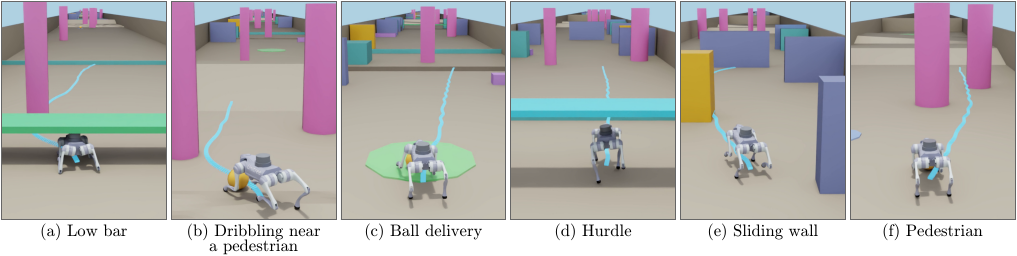}
\caption{\textbf{Unified control for navigation and dribbling:} Simulation snapshot showing the planned path (thin cyan line), the designated drop-off location (green disc), and different types of static and moving obstacles.}
\label{fig:overview}
\end{figure}

\section{Introduction}\label{sec:intro}
Reinforcement learning (RL) in simulation has produced quadrupedal controllers that traverse rough terrain, stairs and
gaps using onboard proprioception and exteroception~\cite{lee2020challenging,kumar2021rma,rudin2022minutes,miki2022wild}.
Most of these controllers solve a locomotion problem: they move the robot's base along a commanded velocity or towards a
goal. Many tasks additionally require the robot to share its space with objects that move and to transport an object
while it walks. Soccer-ball dribbling among obstacles is a representative instance. The ball is unactuated and moves
only through intermittent contacts with the feet; the legs that push it also support the body; and walls, bars, rolling
balls and pedestrians move through the same space. A walking robot must then decide not only where to go but also when:
a sliding wall is passed by waiting for the opening, a pedestrian by yielding before the paths cross. This decision, and
the question of how one planner can make it for both walking and dribbling, are the subject of this paper. We first
review the work it builds on.

Perceptive locomotion controllers combine range or depth data with proprioception, through height
maps~\cite{miki2022wild}, learned scene representations~\cite{hoeller2022scene}, volumetric memories of past
views~\cite{yang2023nvm} or transformers that attend jointly to depth images and joint
states~\cite{yang2022locotransformer}. Parkour controllers add jumping, climbing and crawling, either as separate skills
selected by a navigation policy~\cite{hoeller2023parkour} or within a single
policy~\cite{zhuang2023parkour,cheng2023extreme,luo2024pie}, and planner--tracker pipelines cross discrete terrain at
high speed by sampling foothold plans and selecting the best one in simulated rollouts~\cite{kim2025highspeed}. Navigation is added either end to end, with a policy
that receives a target position and the time left to reach it~\cite{rudin2022advanced}, or hierarchically, with a
navigation layer that commands a locomotion policy~\cite{hoeller2023parkour,lee2024wheeled,zhang2025priors}. Learned
local planners predict a path directly from depth images and are trained by optimising their paths against a cost map
of the environment~\cite{yang2023iplanner,roth2024viplanner}; more generally, privileged information
available only in simulation is distilled into policies with onboard inputs~\cite{chen2020cheating,lee2020challenging}.
These planners output a geometric path or a velocity command for the current instant. A path without timing, however,
cannot express that the robot should stop in front of an opening and go once it is clear.

Avoiding moving objects is a long-standing problem in mobile robotics. Velocity-space methods choose at every instant a
velocity that stays free of collision over a short horizon: the dynamic window approach searches the velocities that
the robot can reach~\cite{fox1997dwa}, velocity obstacles exclude the velocities that lead to a collision with an
obstacle moving at constant velocity~\cite{fiorini1998vo}, and reciprocal formulations extend them to many
agents~\cite{vandenberg2011orca}. Crowd navigation predicts the motion of nearby people~\cite{alahi2016social} and
chooses a trajectory over a time horizon~\cite{trautman2010unfreezing} or learns this choice with deep
RL~\cite{chen2019crowd}. These methods typically assume a wheeled platform on flat ground and agents that are detected
and tracked as objects. For legged robots, navigation among moving obstacles has mostly been addressed with policies
that react to the current observation~\cite{hoeller2021dynamic,sorokin2022sidewalks}: a learned reach-avoid value that
hands control to a recovery policy~\cite{he2024abs}, a navigation policy imitated from human steering
demonstrations~\cite{seo2023prelude}, or obstacles that move adversarially during training~\cite{holgado2025hiqarl}. A
reactive policy can avoid a pedestrian that is already close, but it cannot decide to wait for a sliding wall to open.
On the perception side, motion estimation for autonomous driving has moved from object boxes towards dense grids that
store, for every cell around the vehicle, its occupancy and its motion~\cite{wu2020motionnet,mahjourian2022occflow}. We
adopt such a grid without object classes and summarise it, in the spirit of velocity obstacles, as a map of the walking
velocities that remain free of contact.

Motion priors learned from reference data keep learned motion natural. Policies imitate animal
motion~\cite{peng2020animals}, are rewarded by a discriminator of motion style~\cite{peng2021amp,escontrela2022amp}, or
act in learned skill embeddings and latent action spaces~\cite{peng2022ase,li2020latent,stepien2025latent}. Generative
motion models, such as motion variational autoencoders (VAEs) for animated characters~\cite{ling2020mvae} and
pre-trained generative models for quadrupeds~\cite{han2024lifelike}, provide such spaces; recent work extracts steerable
gaits from unlabelled motion data~\cite{kang2025dogs} or adapts flat-ground priors to rough terrain with a residual
high-level policy~\cite{zhang2025priors}. Without a prior, gaits can also emerge from minimising
energy~\cite{fu2021energy,yang2021gait}. In most of these works the latent space serves velocity tracking or
character animation; the choice between agile skills such as leaping and crawling at an obstacle is left to separate
policies or to the reward.

Legged robots have learned to shoot a ball~\cite{ji2022shooting}, to keep goal~\cite{huang2022goalkeeper} and to use
their front legs as manipulators~\cite{cheng2023legs}. Humanoid robots play soccer and
dribble~\cite{haarnoja2023soccer,wang2025dribblemaster}, and teams of quadrupeds play cooperative and competitive
games~\cite{su2025soccer}. DribbleBot~\cite{ji2023dribblebot} and DexDribbler~\cite{hu2024dexdribbler} track a commanded
ball velocity on open ground, and Zhu et al.~\cite{zhu2025rugged} switch between separately trained dribbling and
locomotion policies on rough terrain. In these works the ball's path is commanded externally or lies on ground without
obstacles; planning where the ball should go among moving obstacles, and passing between dribbling and walking within
one task, remain open.

In this work, we present a unified learning-based control framework for a simulated Unitree Go2 quadruped robot tasked with navigating a long lane containing static and moving obstacles, collecting balls, and dribbling them to designated drop-off locations using only onboard sensing (Fig.~\ref{fig:overview}). The framework combines learning-based perception, temporally aware planning, and task-specific control to enable integrated navigation and ball manipulation in complex environments. A central feature is the use of a shared planning representation for both tasks, allowing the robot to reason about spatial and temporal constraints within a common framework. We train the system through a combination of imitation learning and reinforcement learning and evaluate it across progressively challenging simulated scenarios, including obstacle avoidance, varied terrain, standalone ball dribbling, and integrated navigation and dribbling over full lanes and randomly generated courses. We further investigate robustness to dynamic environments, including scenarios in which information about obstacle motion is unavailable to the planner.

The main contributions of this work are as follows:

\begin{itemize}
    \item We introduce a unified timed-path planning formulation for quadruped navigation and ball dribbling. By jointly predicting spatial trajectories and desired velocities, the planner incorporates temporal reasoning into motion planning, enabling behaviours such as waiting, yielding, and speed regulation without relying on separate rule-based obstacle-avoidance mechanisms.

    \item We develop a recurrent perception architecture that estimates spatial occupancy and motion from onboard observations without object-class supervision. Its predictions are encoded as a map of safe walking velocities, providing a unified representation of static and dynamic environmental constraints for downstream planning.

    \item We present a latent-space locomotion controller based on a frozen motion VAE, allowing a single policy to generate diverse locomotion behaviours, including stepping, leaping, and crawling, while constraining its outputs to a learned repertoire of feasible motions.

    \item We develop a trajectory-conditioned dribbling controller and a distance-based policy handover mechanism. Together, these enable the robot to track planner-generated paths while maintaining continuous control during transitions between locomotion and ball manipulation.
\end{itemize}
The remainder of this paper is organized as follows. Section~\ref{sec:method} details the proposed framework and its constituent components. Section~\ref{sec:results} presents the experimental evaluation, covering navigation, dribbling, and their integration across increasingly challenging environments. Finally, Section~\ref{sec:conclusions} discusses the findings and concludes the paper.

\section{Method}\label{sec:method}
\begin{figure}[t]
\centering
\includegraphics[width=\textwidth]{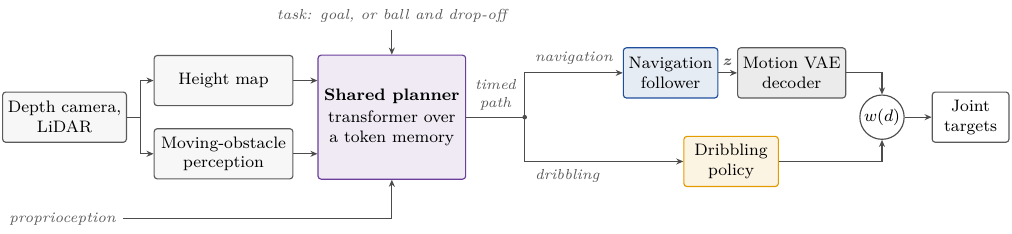}
\caption{\textbf{Controller overview:} The shared planner generates a timed path from onboard maps, the robot state, and the task specification (navigation goal or ball and drop-off location). The resulting path is executed by either the navigation follower, which operates through the motion-VAE decoder using latent variable $\vect z$, or the dribbling policy. A distance-dependent weight $w(d)$, based on the estimated robot--ball distance $d$, blends the joint targets of the two policies (Eq.~\ref{eq:blend}).}
\label{fig:architecture}
\end{figure}

The robot is a Unitree Go2. The controller receives only onboard measurements: the inertial measurement unit (IMU) and joint
encoders provide the base and joint states, and point clouds from a depth camera and a LiDAR provide the terrain, the
moving obstacles, and the ball. A task is a lane of alternating \textit{navigation} and \textit{dribbling} sections. Navigation sections
contain gaps, hurdles, low bars, walls and blocks, together with sliding walls, moving bars that rise and fall, rolling balls, and
pedestrians (in the form of moving cylinders); each dribbling section holds one ball at a pick-up location and one drop-off location. An episode succeeds
when the robot reaches the end of the lane with every ball delivered. The follower and the dribbling policy are trained with proximal policy
optimization (PPO)~\cite{schulman2017ppo} in a massively parallel simulation~\cite{rudin2022minutes,mittal2023orbit}.
Fig.~\ref{fig:architecture} shows the components of the controller: perception turns the point clouds into a height map
and a map of safe walking velocities; the shared planner turns these maps, the robot state and the task into a timed
path; and the navigation follower or the dribbling policy turns the path into joint position targets.

\subsection{Perception of moving obstacles}

\begin{figure}[t]
\centering
\includegraphics[width=\textwidth]{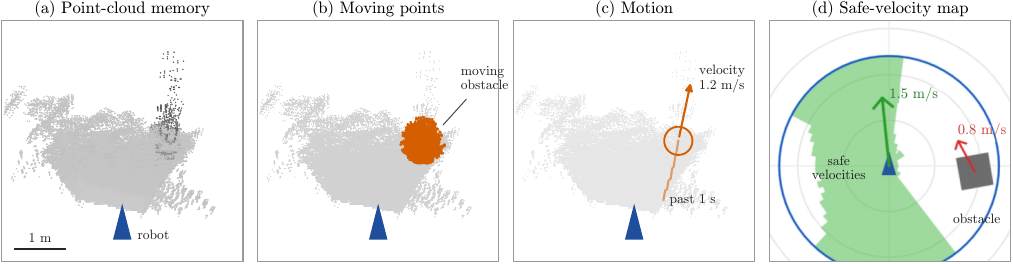}
\caption{\textbf{Perception of moving obstacles (simulation):} The blue triangle denotes the robot in all panels, and (a)--(c) show the same instant in time. (a) Point clouds from recent sensor scans, with darker shading indicating greater height. (b) Points identified as belonging to moving objects (orange). (c) Estimated motion of the detected objects, showing their trajectories over the preceding second, current positions (circles), and estimated velocities (arrows). Panels (b) and (c) illustrate the occupancy and motion information learned by the perception network. (d) Onboard safe-velocity map in the robot's frame, with the robot's heading pointing upwards. Green regions indicate walking velocities predicted to be free of collision. The blue circle marks the maximum speed represented in the map, while grey concentric rings indicate 1 m/s intervals. The grey square represents a moving obstacle, with its estimated velocity shown by the red arrow; the green arrow indicates the robot's velocity.}
\label{fig:perception}
\end{figure}

The point clouds are accumulated into a height map of the terrain around the robot. A height map tells where obstacles
are but not where they are going, so moving objects receive a second representation (Fig.~\ref{fig:perception}). A
recurrent convolutional network reads a fine grid of the fused point clouds around the robot together with the body
state at every planning step, and keeps a memory that is shifted by the robot's odometry from step to step. For every
cell it predicts whether the cell is occupied by a moving object, the planar velocity of that object with its
uncertainty, and whether a static obstacle there blocks the robot. The network is supervised in simulation with the
true occupancy and velocities and uses no object classes; its memory carries the estimates through scans in which an
object is not seen. The predictions are summarized in a safe-velocity map: the moving cells are propagated with their
estimated velocities over a short horizon, and for each walking direction around the robot, the map holds the range of
speeds at which a robot walking straight in that direction stays free of contact with these cells and with the blocking
static cells (Fig.~\ref{fig:perception}d). Only what can be neither passed under nor stepped over counts as blocking, which treats
walls, bars, balls, and people
alike. During training, the range measurements are degraded (Sec.~\ref{sec:dr}), so that the network learns to carry
its estimates through missed detections. The velocities that propagate the moving cells come from
Kalman tracking. Moving cells are grouped into connected clusters, which are subsequently tracked using a constant-velocity Kalman filter. Each track maintains an estimate of the object's planar position $\vect q$ and velocity $\dot{\vect q}$. Between consecutive scans, the state is propagated according to
\begin{equation}
\begin{aligned}
\hat{\vect q}_{k|k-1}
&= \vect q_{k-1|k-1}
 + \Delta t\,\dot{\vect q}_{k-1|k-1}, \\
\hat{\dot{\vect q}}_{k|k-1}
&= \dot{\vect q}_{k-1|k-1},
\end{aligned}
\end{equation}
where $\Delta t$ is the interval between scans. Upon observing a cluster center $\vect m_k$, the filter computes the position innovation
\begin{equation}
\vect e_k = \vect m_k - \hat{\vect q}_{k|k-1},
\end{equation}
and updates the position and velocity estimates as
\begin{equation}
\begin{aligned}
\vect q_{k|k}
&= \hat{\vect q}_{k|k-1} + \alpha\,\vect e_k, \\
\dot{\vect q}_{k|k}
&= \hat{\dot{\vect q}}_{k|k-1}
 + \frac{\beta}{\Delta t}\,\vect e_k,
\end{aligned}
\end{equation}
where $\alpha$ and $\beta$ are fixed gains set to their steady-state values. This avoids propagating the filter covariance for each track, reducing the computational cost when simulating multiple robots. The data association assigns each cluster to the nearest predicted track within a speed-dependent gating region. The gate expands with track speed to accommodate larger displacements between scans, particularly for fast-moving objects, such as rolling balls. Tracks are confirmed after two successful associations, thus rejecting transient spurious clusters. Confirmed tracks are propagated using their predicted states during temporary occlusions or when objects leave the sensor field of view, and are terminated after repeated missed detections when they are expected to be observable. By integrating measurements over successive scans, the tracker produces smoother velocity estimates that remain available through brief occlusions. These estimates provide a more temporally consistent representation of object motion for constructing the safe-velocity map than estimates obtained from individual scans. The tracked trajectories are also used to visualize object motion in Fig.~\ref{fig:perception}c.

\subsection{Motion VAE}
\begin{figure}[t]
\centering
\includegraphics[width=\textwidth]{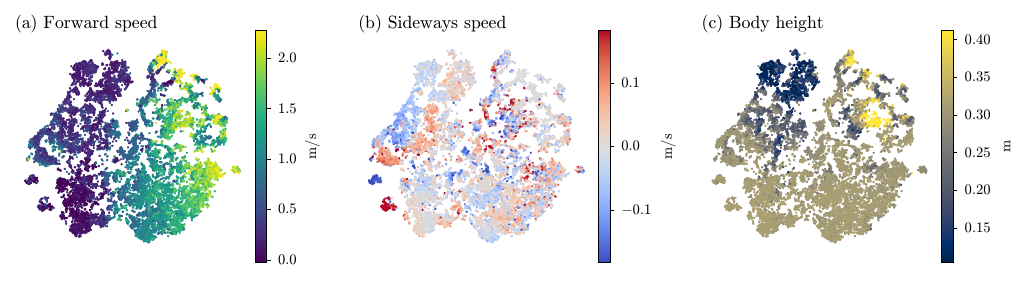}
\caption{\textbf{Latent space of the motion VAE} (t-SNE embedding~\cite{maaten2008tsne}): Each point is the encoder's latent at the start of a motion segment, taken from a sample of clips from the motion library, including obstacle crossings. The same embedding is coloured by (a)~the forward speed, (b)~the sideways speed, and (c)~the body height of the clip at that moment.}
\label{fig:vae}
\end{figure}

Locomotion skills are represented by one latent space learned with a variational autoencoder~\cite{kingma2013vae} on a
library of Go2 motion clips of walking, trotting, running, turning, stopping, stepping back, crawling, leaping, and
jumping~\cite{ling2020mvae}. The encoder maps a short window of a clip and the robot state to a distribution over a
low-dimensional latent; the decoder maps a latent sample and the robot state to joint position targets and a stride
frequency. Encoder and decoder are trained jointly with PPO in the physics simulator, with a reward for following the
clip and a Kullback--Leibler term towards a learned prior that is conditioned on the robot state, so that decoded
motions are dynamically feasible and every latent the prior considers likely in a state decodes to a plausible motion.
After training, the decoder is frozen.
Without skill labels, similar motions lie close together in the latent space (Fig.~\ref{fig:vae}).

\subsection{Shared planner}

\begin{figure}[t]
\centering
\includegraphics[width=\textwidth]{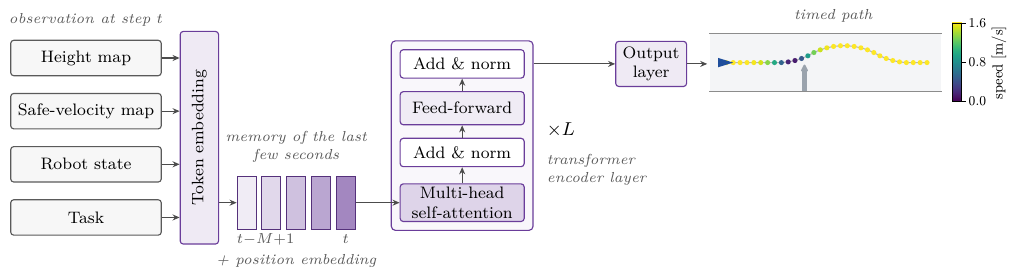}
\caption{\textbf{Shared planner:} One token per planning step; the tokens from the last few seconds pass through $L$ transformer encoder layers and an output layer to give the timed path (colour: planned speed). Here the robot slows while a moving obstacle (grey arrow) crosses the lane and speeds up after it.}
\label{fig:planner}
\end{figure}

At every planning step $t$ the observation $\vect o_t=(\vect H_t,\mathcal V_t,\vect x_t,\vect g_t)$, consisting of the
height map, the safe-velocity map, the robot state and the task (where to go), is embedded into one token. A
transformer~\cite{vaswani2017attention} with a learned position embedding attends over the tokens of the last few
seconds; an output layer maps the newest token to the plan (Fig.~\ref{fig:planner}). The memory retains terrain that
has left the field of view and reveals how obstacles move. The task $\vect g_t$ is the goal direction in navigation and
the ball and drop-off positions in dribbling; the dribbling input enters through a zero-initialised layer, so that the
navigation planner is extended to dribbling without changing its initial behaviour. The plan consists of $K$ bounded
heading changes $\delta_k$, which define a path of points at a fixed spacing $\Delta s$, and $K$ speeds $v_k$, one for
each of $K$ consecutive time steps of length $\Delta t$:
\begin{equation}
(\delta_k,v_k)_{k=1}^{K}=\pi_{\text{plan}}(\vect o_{t-M+1},\dots,\vect o_t),\qquad
\vect p_{k}=\vect p_{k-1}+\Delta s\,(\cos\psi_k,\ \sin\psi_k)^\top,\quad \psi_k=\psi_0+\textstyle\sum_{j\le k}\delta_j ,
\label{eq:plan}
\end{equation}
where $M$ is the length of the memory and $\vect p_0$, $\psi_0$ are the start and initial direction of the path. Every
path is thus smooth by construction. The speeds set how far along the path the robot should be after each time step:
at $t_k=t+k\Delta t$ it should have covered the arc length $\Delta t\sum_{j\le k}v_j$, which gives the timed points
$\hat{\vect p}(t_k)$ on the path. A planned stop is a run of zero speeds, so that the planner can halt before a sliding
wall and go when it opens. In dribbling the path starts at
the ball and describes where the ball should go. The planner first imitates a
privileged planner, available only in simulation, that simulates a set of candidate motions (keeping the course, stopping,
sidestepping, steering and speeding up) and scores them with the true geometry, the true motion of the sliding walls and
bars and the current velocities of pedestrians and balls; it is fitted to the best candidate on the states it visits
itself~\cite{ross2011dagger}, with the clearance objective of Eq.~\eqref{eq:l_plan}, and is refined with PPO
on the task reward in the complete system. An auxiliary head that predicts the robot's
own motion regularises its features.

\begin{figure}[t]
\centering
\includegraphics[width=\textwidth]{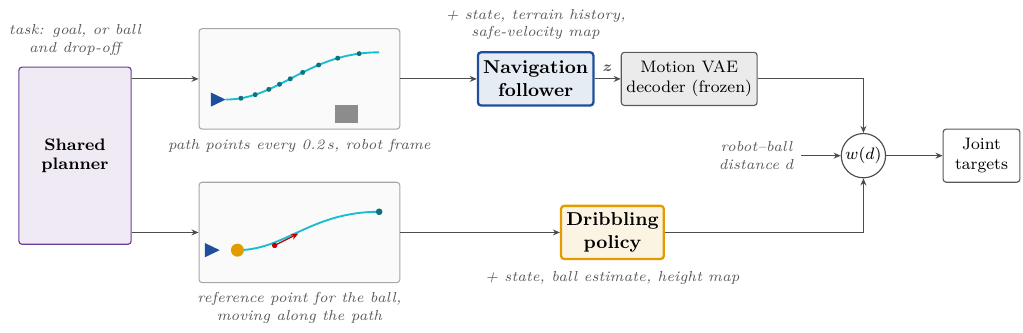}
\caption{\textbf{From the timed path to joint targets:} The navigation follower reads the path points at fixed time steps (top row), so their spacing encodes the planned speed, and acts through the frozen motion-VAE decoder. The dribbling policy (bold orange box) keeps the ball close to a reference point that moves along the path (bottom row). The weight $w(d)$ of Eq.~\eqref{eq:blend} blends their joint targets.}
\label{fig:executors}
\end{figure}

\subsection{Navigation follower}

The follower (Fig.~\ref{fig:executors}) reads the near part of the timed path as the timed points
$\hat{\vect p}(t+j\Delta t)$, $j=1,\dots,J$, expressed in the robot frame; their spacing encodes the planned speed. With the robot state $\vect x_t$, a short history of the terrain
around the robot $\vect H_{t-h:t}$ and the safe-velocity map, it selects a latent of the frozen decoder $D$,
\begin{equation}
\vect z_t=\pi_{\text{fol}}\big(\hat{\vect p}(t+\Delta t),\dots,\hat{\vect p}(t+J\Delta t),\,\vect x_t,\,\vect H_{t-h:t},\,\mathcal V_t\big),\qquad
\vect a_{\text{nav}}=D(\vect z_t,\vect x_t),
\label{eq:follower}
\end{equation}
and is trained with PPO to track the path in position and time (Eq.~\eqref{eq:r_fol}). Acting only through the decoder
confines it to the gait manifold of the library: shuffling with very short steps or moving with extreme postures cannot
be expressed, while stepping over hurdles, leaping across gaps and crouching under bars arise when the follower selects
the corresponding regions of the latent space.

\subsection{Dribbling policy}
Ball control requires fast, precise foot--ball contacts that are not part of the locomotion library, so the dribbling policy directly outputs joint targets $\vect a_{\text{dribble}}$. It receives a reference point that moves along the planner's path, expressed relative to the ball, the base and joint states, the estimated ball position and velocity, and a height map of the ground around the robot. In the last training stage (Sec.~\ref{sec:training}), it also receives a coarse representation of the surroundings derived from the follower's sensor map, allowing it to react to obstacles and pedestrians close to the ball. It is trained on randomly generated reference paths (smooth curves with turns, stops and changing speeds) through successive stages involving flat ground, terrain with holes and walls, and the full courses. On the terrain courses, the reference paths are also generated by a separately trained path generator that steers the ball around holes. The reward encourages the ball to remain close to the reference point and move with it, while regularizing the robot towards a regular trotting gait (Eq.~\eqref{eq:r_drib}, Sec.~\ref{sec:res_drib}). Because the policy learns from diverse reference paths rather than solely from the output of a single planner, it can already follow paths generated by the shared planner before the two are fine-tuned together in the last training stage.

\subsection{Combination of navigation and dribbling}
\begin{figure}[t]
\centering
\includegraphics[width=0.7\textwidth]{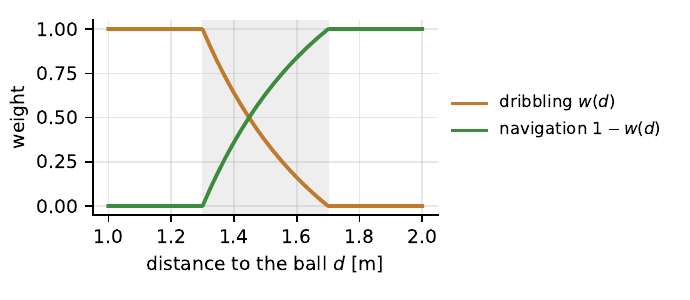}
\caption{\textbf{Distance-dependent blending of the two controllers:} The weight of the dribbling policy, $w(d)$, and of the navigation follower, $1-w(d)$, as a function of the estimated robot--ball distance $d$ (Eq.~\ref{eq:blend}). Close to the ball, only the dribbling policy acts; far from it, only the follower acts. In the shaded band between $d_0$ and $d_1$, the joint targets of the two controllers are blended, so the robot switches smoothly between skills without discontinuities in its commands.}
\label{fig:blend}
\end{figure}

The follower (through the decoder) and the dribbling policy produce actions of the same form, so they are combined in
action space. With $d$ the estimated distance between robot and ball, the joint targets sent to the robot are
\begin{equation}
\vect a=w(d)\,\vect a_{\text{dribble}}+\big(1-w(d)\big)\,\vect a_{\text{nav}},\qquad
w(d)=\operatorname{clip}\!\Big(\frac{d^{-3}-d_1^{-3}}{d_0^{-3}-d_1^{-3}},\,0,\,1\Big),
\label{eq:blend}
\end{equation}
so that only the follower acts far from the ball, only the dribbling policy acts close to it, and the weight changes
smoothly in between (Fig.~\ref{fig:blend}; mixing node in Fig.~\ref{fig:architecture}). The same function applies when
the ball moves away from the robot. A single action stream thus controls the robot over the whole task: approaching the
ball, dribbling it to the drop-off location, crossing the next navigation section and approaching the next ball.

\subsection{Training procedure}\label{sec:training}

The components are trained in stages: the motion VAE on the clip library; the follower and the planner on obstacle
courses, the follower with PPO on the reward of Eq.~\eqref{eq:r_fol} and the planner on the objective of
Eq.~\eqref{eq:l_plan}; and the dribbling policy first on
commanded ball velocities on flat ground and then on reference paths. Both skills can be learned from an untrained
network, as shown for an early navigation policy in the latent space of the motion VAE (not the final follower) in
Fig.~\ref{fig:train_nav} and for the dribbling policy in Fig.~\ref{fig:train_drib}. In the last stage the complete system is
trained on full courses: the planner learns its dribbling input with PPO on the task reward of Eq.~\eqref{eq:r_task},
and the follower and the dribbling policy are fine-tuned online with PPO in the same episodes, with a penalty that
keeps each close to its network from the previous stage so that no skill is lost. The motion decoder stays frozen
throughout. Courses are generated procedurally at increasing
difficulty, and the courses, the robot's physical parameters, and its sensing are randomized
(Sec.~\ref{sec:dr}). Each
episode starts with the robot away from the ball, so that the hand-over occurs in every episode. Privileged information is used only during training (by the privileged planner, the critics, the training objectives and rewards, and the supervision of the perception network); every deployed network reads onboard quantities only.

\subsection{Domain randomization}\label{sec:dr}
Every deployed network is trained in simulation and must eventually act on a robot whose parameters, sensors and
surroundings differ from the simulated ones. Domain randomization exposes the networks to a distribution of such
differences instead of a single nominal model, so that they do not exploit details of the simulator~\cite{tobin2017domain,peng2018sim}.
The randomized quantities fall into four groups (Table~\ref{tab:dr}).

\emph{Physical parameters} of the robot and the ball are drawn once per robot; they change how far a step carries the
body and how far a push carries the ball. \emph{Disturbances} are random velocity impulses on the trunk, from which the
policies learn to recover. \emph{Sensing} is degraded the way real range sensors are: returns are perturbed with noise
proportional to their range or dropped, and only surfaces in the sensors' line of sight are observed, so that moving
objects are missed in some scans. \emph{Courses} are random as well: the layout and order of the sections, the sizes of gaps,
hurdles, bars and walls, the widths of openings, the speeds and periods of sliding walls and moving bars, the launch
positions and speeds of rolling balls, the walking speeds and directions of pedestrians, the ball's pick-up and drop-off
locations, and the robot's initial pose. The courses become harder over training through a curriculum, while the
physical and sensing parameters are randomized from the start.

\begin{table}[t]
\centering
\small
\caption{\textbf{Domain randomization:} Parameters are sampled uniformly: per robot for physical parameters, per event for disturbances and per measurement for sensing. Course parameters are drawn per episode, with a curriculum on their difficulty.}
\label{tab:dr}
\begin{tabular}{@{}llr@{}}
\toprule
Group & Quantity & Range \\
\midrule
Physical & Friction coefficient (robot) & $0.6$--$1.2$ \\
 & Restitution (robot) & $0$--$0.1$ \\
 & Added trunk mass & $-0.5$ to $+1.5$\,kg \\
 & Trunk centre-of-mass shift & $\pm2$\,cm ($x,y$), $\pm1$\,cm ($z$) \\
 & Ball mass & $0.20$--$0.45$\,kg \\
 & Ball friction / restitution & $0.3$--$0.9$ / $0.2$--$0.7$ \\
 & Ball ground drag ($F=-C|\boldsymbol{v}|\boldsymbol{v}$), $C$ & $0$--$1.5$\,kg/m \\
Disturbance & Trunk velocity impulse, every $1$--$3$\,s & $\pm0.3$\,m/s; $\pm0.3$\,rad/s (roll, pitch), $\pm0.4$\,rad/s (yaw) \\
Sensing & Range noise & $2\,\%$ of range \\
 & Dropped returns & $10\,\%$ \\
Course & Initial position / heading & $\pm0.3$\,m / $\pm0.2$\,rad \\
 & Obstacle sizes, speeds and timing & curriculum \\
\bottomrule
\end{tabular}
\end{table}

\section{Results}\label{sec:results}
All results are obtained in simulation. An evaluation course is a lane of about 180\,m bounded by
side walls, with the sections described in Sec.~\ref{sec:method}; dribbling sections lie on flat ground or on ramps,
stairs, rough ground and hills. The layout, the obstacle sizes and the obstacle motions are drawn from a random seed. A
run ends when the robot reaches the end wall of the lane, when it touches a moving obstacle, when its body hits a static
obstacle or it falls, or when it stops making progress (stall); light contacts of the lower legs with static obstacles
do not end a run. We first evaluate navigation through static obstacles, moving obstacles and terrain
(Sec.~\ref{sec:res_nav}), then dribbling (Sec.~\ref{sec:res_drib}), and finally the combination of both skills on full
courses (Sec.~\ref{sec:res_comb}).

\begin{figure}[!t]
\centering
\includegraphics[width=\textwidth]{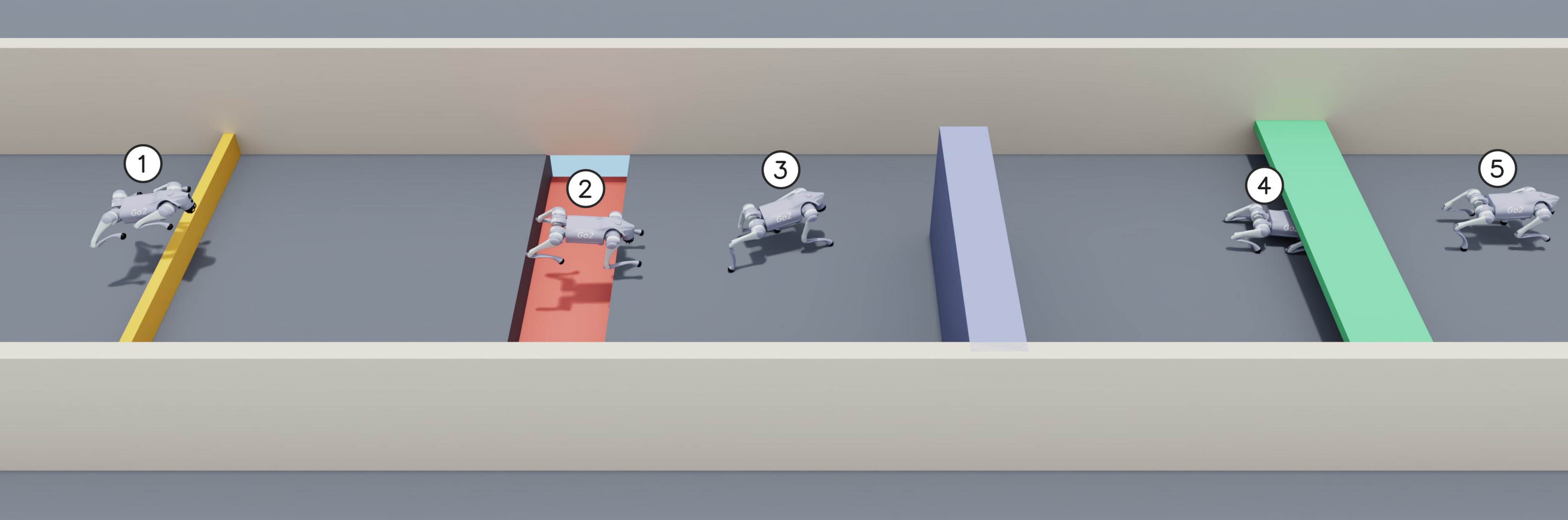}
\caption{\textbf{Navigation through static obstacles:} A single network enables the follower to cross a hurdle, a gap, a wall and a low bar.}
\label{fig:res_nav}
\end{figure}

\subsection{Navigation through static obstacles, moving obstacles and terrain}\label{sec:res_nav}\label{sec:static}\label{sec:moving}
Fig.~\ref{fig:res_nav} shows the follower on a navigation section with every static obstacle type. The same network,
with the same inputs, steps over the hurdle, leaps the gap, walks around the wall and crawls under the low bar. No skill
label is given: the follower only selects a point in the latent space of the motion VAE, and the region of that space it
selects changes with the terrain ahead. Because every action passes through the frozen decoder, the transitions between
skills keep the gait of the motion library: the robot does not shuffle or stretch its legs to clear an obstacle, and it
returns to a regular trot after each one.

\begin{figure}[!tbp]
\centering
\includegraphics[width=0.8\textwidth]{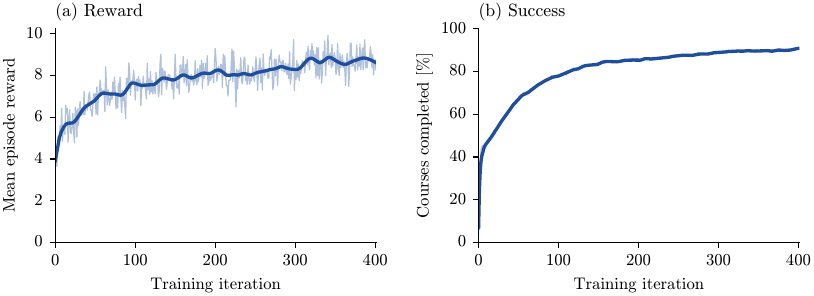}
\caption{\textbf{Training of the navigation policy in simulation:} (a)~Mean episode reward and (b)~share of completed courses for an early navigation policy acting in the motion-VAE latent space (not the final follower), trained from scratch on static-obstacle courses of increasing difficulty. Thin lines show logged values and thick lines show smoothed values.}
\label{fig:train_nav}
\end{figure}

\paragraph{Reward of the navigation follower:} The follower is rewarded mainly for executing the timed path; where to
go is the planner's decision. With $\vect p$ and $\vect v$ the robot's planar position and velocity,
$\hat{\vect p}$ the point at which the plan issued a short time earlier places the robot now, and $\hat{\vect v}$ the
velocity of the plan at this instant, the reward per control step is
\begin{equation}
r_{\text{fol}} = w_p\,e^{-\|\vect p-\hat{\vect p}\|^2/\sigma_p^2} + w_v\,e^{-\|\vect v-\hat{\vect v}\|^2/\sigma_v^2}
 + w_x\,v_x + w_g\,\mathds{1}_{\text{goal}} - w_f\,\mathds{1}_{\text{fall}} + r_{\text{cross}} + r_{\text{reg}} .
\label{eq:r_fol}
\end{equation}
The position term measures whether the robot is where the plan said it would be, and the velocity term whether it moves
as the plan prescribes now; the second term is needed because a position error alone cannot distinguish a planned stop,
sidestep, or step back from walking on. Comparing with a plan made a short time earlier, and not with the newest plan,
keeps the follower from being paid for a plan that has already adapted to its own error. A small term on speed
$v_x$ along the lane and a bonus for reaching the end of the lane keep the robot from choosing a slow plan. A fall, i.e.\ a trunk contact
with the ground or an obstacle, a roll-over, or a drop into a gap, ends the episode with a large penalty $w_f$, which
dominates every other term. $r_{\text{cross}}$ contains a few terms for static crossings: a bonus for passing a
hurdle or gap with a jump that started in front of it, and penalties for walking into a hurdle or jumping on open
ground. $r_{\text{reg}}$ contains small penalties on the rate and jerk of the latent action, the trunk tilt, the turning
rate, and foot stumbles, which keep the motion smooth. Because the action is a latent of the frozen motion decoder, no
reward on joint torques or foot clearance is needed: the gait style comes from the motion library. Fig.~\ref{fig:train_nav} shows an early navigation policy that acts in the same latent space (not the final follower)
learning to complete static-obstacle courses from an untrained network: reward and success rise steeply over the first
hundred iterations and then more slowly, reaching about nine in ten completed courses.

\begin{figure}[!tbp]
\centering
\includegraphics[width=0.94\textwidth]{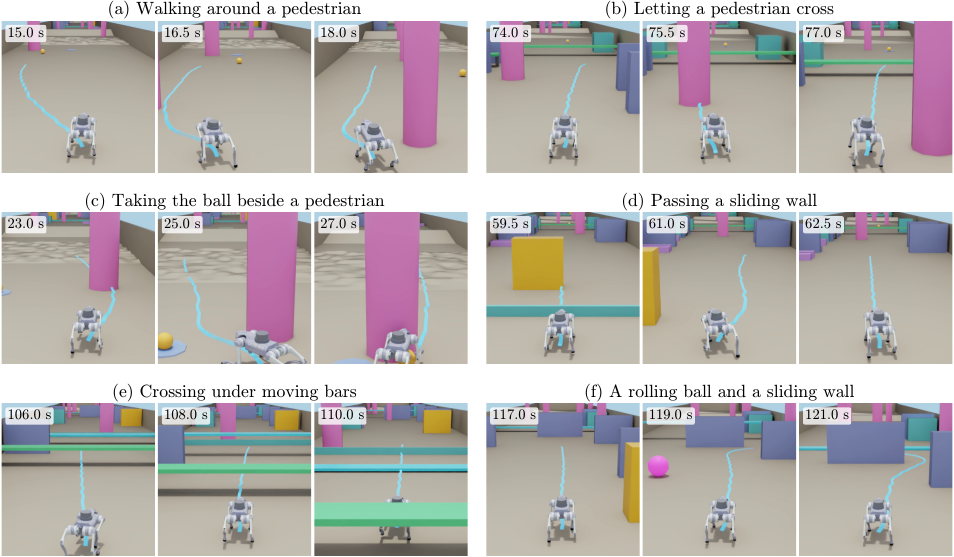}
\caption{\textbf{Navigation and dribbling among moving obstacles:} Simulation; each encounter is shown at three moments, with the time given in the corner of each frame. The thin cyan line shows the planned path.}
\label{fig:res_movers}
\end{figure}

\paragraph{Moving obstacles:} Moving obstacles are handled through the timed path. Fig.~\ref{fig:res_movers} shows six encounters from
two runs, covering every kind of moving obstacle on the course. On the way to a ball, the path bends around a pedestrian
who walks into the lane (a); when a pedestrian crosses directly ahead, the robot lets it pass and continues behind it
(b). The robot passes a sliding wall (d), crosses a section of moving bars (e) and bends its path away from a
rolling ball that enters the lane in front of a sliding wall (f). In every case, the detour or the pause comes from the shape and speed profile of the plan.

\paragraph{Training objective of the planner:} The planner is trained on stored inputs once the time span of each plan
has passed, so that the true positions of all obstacles over the plan are known. With $\vect P=(\hat{\vect p}(t_1),\dots,\hat{\vect p}(t_K))$ the timed points of the plan (Eq.~\eqref{eq:plan}), $\vect P^\star$ the
corresponding timed points of the privileged planner, $\vect
o_j(t)$ the true position of obstacle $j$ at time $t$ and $c_j$ its required clearance, the planner minimizes
\begin{equation}
\mathcal L_{\text{plan}} = w_D\,\|\vect P-\vect P^\star\|^2
 + w_O\sum_{k}\sum_{j}\operatorname{relu}\!\big(c_j-\|\hat{\vect p}(t_k)-\vect o_j(t_k)\|\big)^2
 + w_C\,\|\vect P_t-\vect P_{t-1}\|^2 + w_F\,\phi(\vect P) .
\label{eq:l_plan}
\end{equation}
The first term imitates the privileged planner. The second is the term that handles moving obstacles: each planned point
is checked against where every pedestrian, ball, sliding wall, and bar \emph{will be} when the robot reaches that point,
so a path that would meet an obstacle is penalized even if the obstacle is far away when the plan is made, and the
planner learns to change both the shape of the path and its speed profile to keep clear. The same term applies to the
static obstacles and the lane boundaries with time-independent positions. The third term makes consecutive plans agree,
which prevents the plan from flickering between two detours, and $\phi$ penalizes plans the follower cannot execute
(speeds, sideways speeds, backward speeds and accelerations beyond its limits). Because the clearance term uses the
true motion of the obstacles, it corrects the planner where imitation alone would copy an error of the privileged
planner.

\paragraph{Moving obstacles in the rewards:} Besides the planner objective, the follower's reward contains, in addition to the terms of Eq.~\eqref{eq:r_fol}, a small set of terms for moving obstacles. A contact with a moving obstacle
ends the episode, which forfeits all later reward. A bonus is paid each time a sliding wall, moving bar or rolling ball
has been passed without contact. Three terms read the safe-velocity map: a reward when the robot's velocity lies in
the safe set, a penalty that grows as the predicted time to contact at the current velocity shrinks, $e^{-2t_{\text{TC}}}$,
and a penalty for standing still although every velocity is safe, which prevents the trivial solution of waiting
indefinitely.

\subsection{Dribbling}\label{sec:res_drib}
\begin{figure}[!tbp]
\centering
\includegraphics[width=0.8\textwidth]{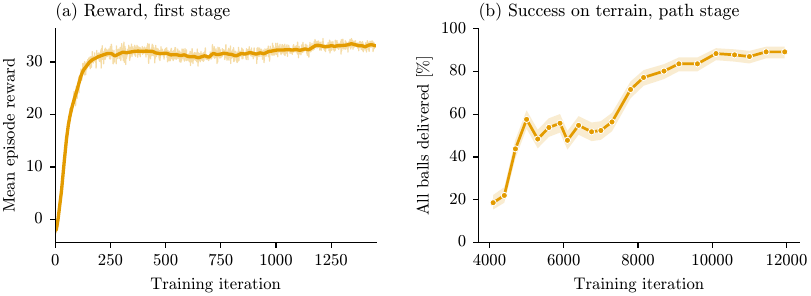}
\caption{\textbf{Training of dribbling} (simulation): (a)~Mean episode reward of the first stage, trained from scratch to move the ball at commanded velocities on flat ground. (b)~Checkpoints of the path-following stage (Eq.~\eqref{eq:r_drib}; iterations as numbered by the training run): episodes in which all three balls are delivered on a terrain lane, 500 robots each (band: 95\,\% Wilson interval).}
\label{fig:train_drib}
\end{figure}

\paragraph{Reward of the dribbling policy:} The dribbling policy follows a reference point $\vect p_{\text{ref}}$ that
moves along the planner's path with velocity $\vect v_{\text{ref}}$. With $\vect b$ the ball position,
\begin{equation}
r_{\text{drib}} = w_d\Big(0.7\,e^{-\|\vect b-\vect p_{\text{ref}}\|^2/\sigma_b^2}
 + 0.3\,e^{-\|\dot{\vect b}-\vect v_{\text{ref}}\|^2/\sigma_{\dot b}^2}\Big) + r_{\text{gait}} ,
\qquad \sigma_{\dot b}=\sigma_0+\sigma_1\min(\|\vect v_{\text{ref}}\|,1),
\label{eq:r_drib}
\end{equation}
which pays the policy for keeping the ball at the reference point and moving it with the reference velocity. The
velocity tolerance grows with the reference speed, so that a stopped reference demands a ball that is nearly at rest.
The policy is first trained from scratch to move the ball at commanded velocities on flat ground, whose reward rises
within a few hundred iterations and levels off (Fig.~\ref{fig:train_drib}a), and then on reference paths over terrain with
this reward, during which the share of episodes with all balls delivered grows from about a fifth to almost nine in ten
(Fig.~\ref{fig:train_drib}b).
$r_{\text{gait}}$ rewards regular swing and stance phases of a trot and penalises spreading of the rear legs, which
otherwise drift sideways while the front legs handle the ball.

\begin{figure}[!t]
\centering
\includegraphics[width=0.88\textwidth]{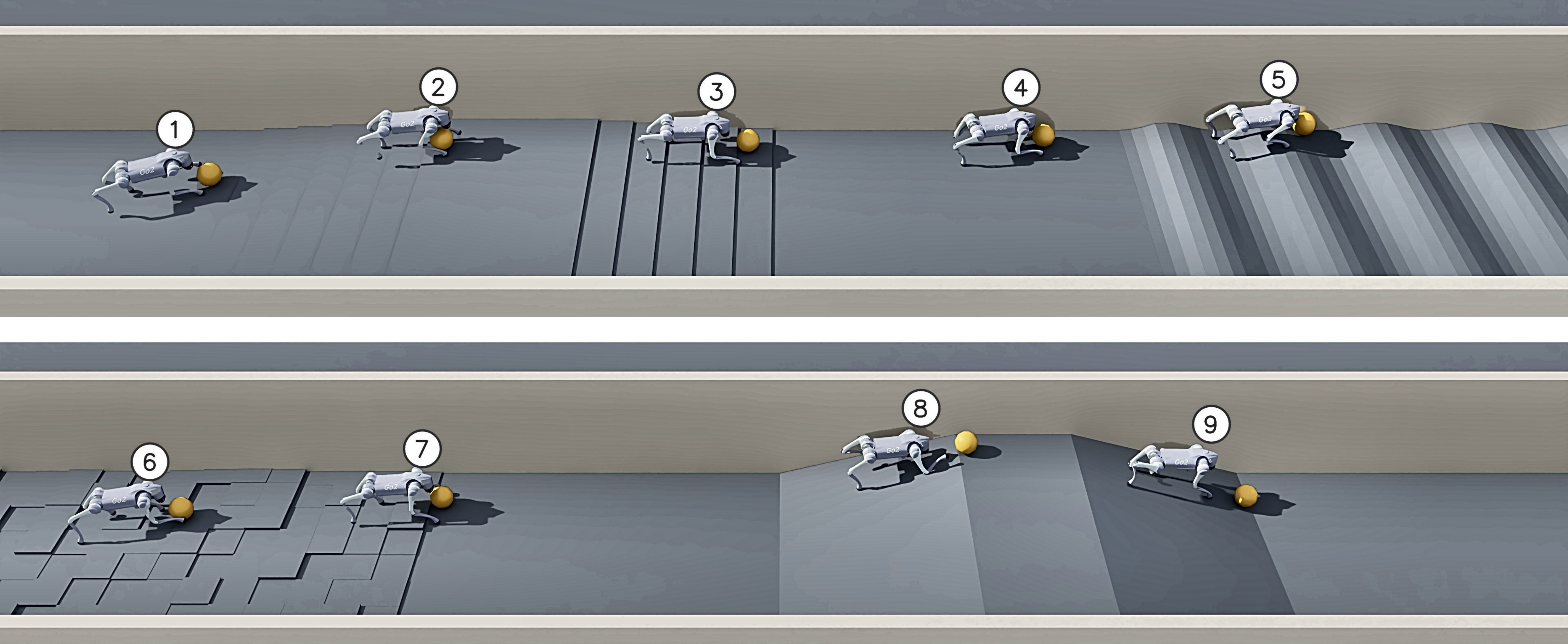}
\caption{\textbf{Dribbling over terrain:} Simulation, multi-exposure; numbers indicate the order of the poses. The dribbling policy moves the ball over a ramp, stairs, waves, blocks and a hill.}
\label{fig:res_drib}
\end{figure}

\begin{figure}[!tbp]
\centering
\includegraphics[width=0.84\textwidth]{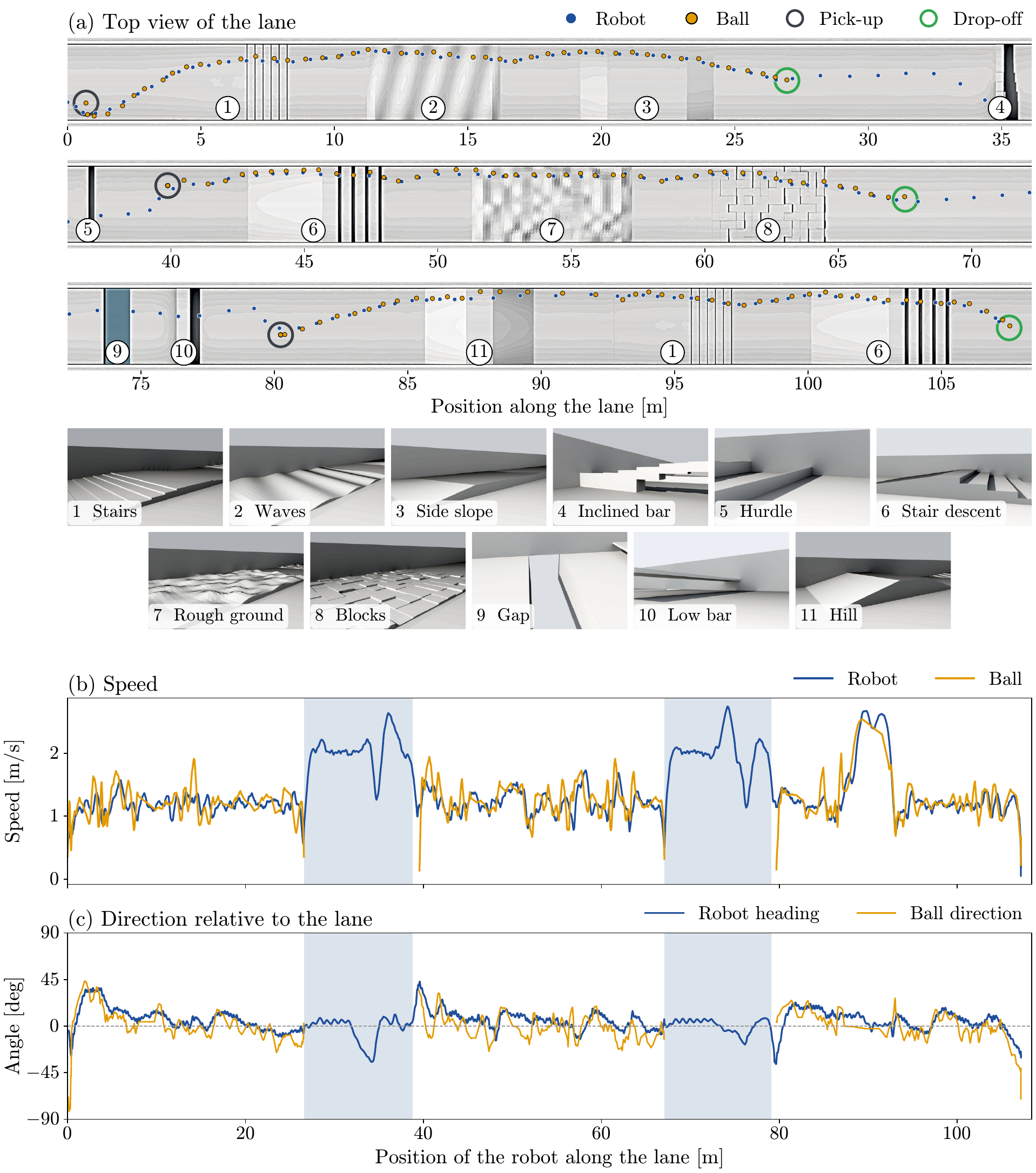}
\caption{\textbf{Dribbling along a lane with eleven terrain and obstacle types} (Simulation): (a)~Top view of the robot (blue) and the ball (orange), shown every 0.5\,s. Grey circles mark the pick-up points and green circles the drop-off points; numbers refer to the terrain and obstacle types shown below. (b)~Speed and (c)~direction relative to the lane as functions of the robot's position along the lane. Shading marks the phases in which the robot navigates between balls.}
\label{fig:res_lane}
\end{figure}

Fig.~\ref{fig:res_drib} shows the dribbling policy on uneven terrain. The policy keeps the ball just ahead of the
front legs, touches it with short pushes and adapts its stride to the terrain under both the robot and the ball. Fig.~\ref{fig:res_lane} follows one run over a dribbling lane of about 110\,m with eleven terrain and
obstacle types. While dribbling, the speed and direction of the ball track those of the robot on every surface
(Fig.~\ref{fig:res_lane}b,c); between balls, the robot switches to navigation and runs to the next pick-up location at
a higher speed (shaded).

\paragraph{Dribbling among pedestrians:} The same plan keeps the ball clear of pedestrians: the robot takes a ball
next to a pedestrian and dribbles it away along a path that bends around them (Fig.~\ref{fig:res_movers}c).

\subsection{Navigation and dribbling combined}\label{sec:res_comb}\label{sec:run}\label{sec:eval}
\paragraph{Reward of the combined system:} In the stage in which the planner learns its dribbling input, the reward is
\begin{equation}
r_{\text{task}} = w_\Phi\,\Delta\Phi + w_{\text{del}}\,\mathds{1}_{\text{delivered}} + w_{\text{pass}}\,n_{\text{passed}}
 - w_f\,\mathds{1}_{\text{fall}} - w_{\text{out}}\,\mathds{1}_{\text{out}} - w_t ,
\label{eq:r_task}
\end{equation}
where $\Delta\Phi$ is the gain of a potential that increases as the ball approaches its drop-off location and the robot
approaches the ball, $\mathds{1}_{\text{delivered}}$ marks a delivered ball, $n_{\text{passed}}$ counts moving obstacles
passed without contact, $\mathds{1}_{\text{out}}$ marks the robot or the ball leaving the course and $w_t$ is a small
cost per step that makes waiting expensive. Delivering a ball and falling carry the largest weights, so that waiting is worthwhile only where a moving obstacle requires it.

\begin{figure}[!tbp]
\centering
\includegraphics[width=0.88\textwidth]{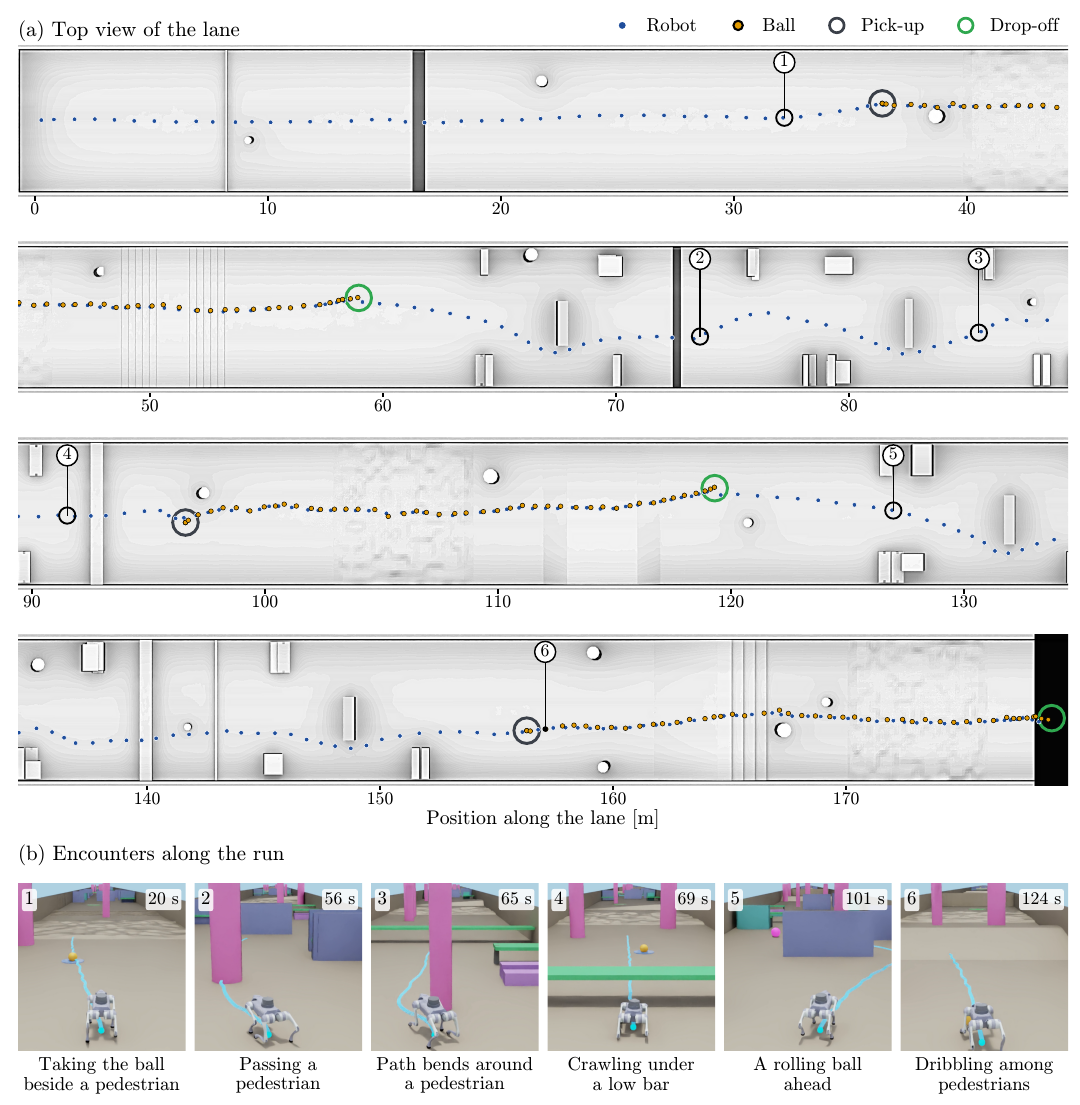}
\caption{\textbf{A run along the full lane} (Simulation): (a)~Top view of the robot (blue) and the ball (orange), shown every 0.5\,s. Numbers mark the encounters shown in (b). White discs indicate pedestrians and rolling balls at the time of rendering. (b)~Frames from behind the robot at each encounter. The thin cyan line shows the planned path.}
\label{fig:run}
\end{figure}

\paragraph{A run along the full lane:} Fig.~\ref{fig:run} shows a run on a new course, in which the robot delivers all three balls, the last one
next to the end wall of the lane. The top view (a) is assembled from overhead renders of the course and shows the
robot and the ball every 0.5\,s. The robot dots are spaced widely in the navigation sections, where it runs between
balls, and closely in the dribbling sections, where it keeps the ball just ahead of its front legs; the path bends
around the blocks and walls of the navigation sections, and the robot passes between navigation and dribbling three
times without stopping. The frames below (b) show the encounters marked
along the path: the robot takes a ball next to a pedestrian (1), passes pedestrians at close range (2) and bends its path
around one ahead (3), crawls under a low bar (4), keeps clear of a rolling ball (5) and dribbles the last ball with
pedestrians ahead (6).

\begin{figure}[!tbp]
\centering
\includegraphics[width=\textwidth]{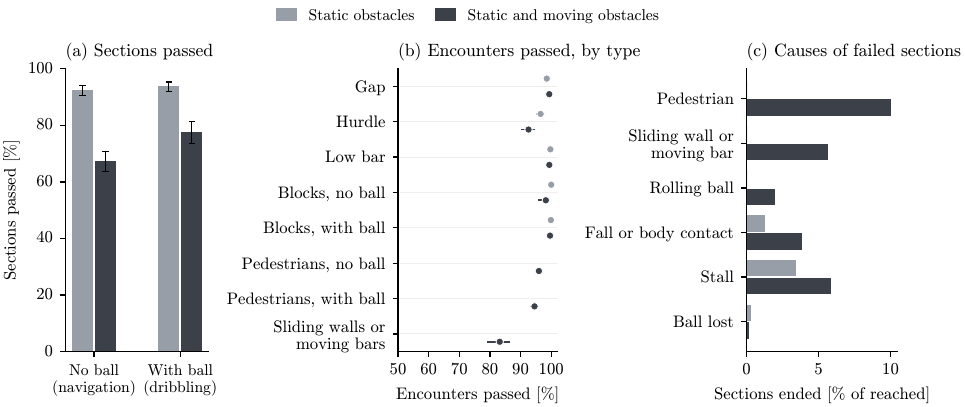}
\caption{\textbf{Evaluation over random courses} (Simulation): 313 runs with static obstacles and 314 runs with static and moving obstacles, on the same courses. Bars show 95\,\% Wilson intervals. (a)~Share of reached sections that are passed, without the ball (navigation sections) and with the ball (dribbling sections); the two kinds of section contain different obstacles. (b)~Share of encounters passed, by obstacle type. Types met fewer than 20 times are omitted, and encounters with rolling balls are not counted, because their contacts appear in (c). (c)~Causes of failed sections, as a share of the sections reached.}
\label{fig:eval}
\end{figure}

\paragraph{Evaluation over random courses:} We ran the controller on 314 courses generated from new random seeds, each a full lane with every obstacle type and
three balls to deliver, and on 313 of the same courses with every moving obstacle removed, which leaves the gaps, hurdles, low
bars, walls, blocks and the terrain of the dribbling sections unchanged; only the pick-up and drop-off locations are
redrawn within their zones (Fig.~\ref{fig:eval}). Because every course alternates
navigation and dribbling sections, each run is evaluated per section: a navigation section counts as passed when the
robot reaches the next pick-up location, and a dribbling section when its ball is delivered. Only sections that the
robot reached enter the shares, so that a run that ends early is not counted against the sections it never saw.
A ball counts as delivered when it slows to below 0.5\,m/s within 0.45\,m of the drop-off location, and as lost when it falls more than 0.15\,m below the ground or leaves the lane; a lost ball ends the run. A stall is progress of less than 0.5\,m within 10\,s.

\paragraph{Courses with static obstacles:} On the courses without moving obstacles, the robot passes more than nine in ten
navigation and dribbling sections, and almost three quarters of the runs deliver all three balls and reach the end of
the lane. Every static obstacle type is crossed in more than 96\,\% of the encounters (Fig.~\ref{fig:eval}a,b). Most of the remaining runs end in a stall, in which the robot stops making
progress; falls and body contacts with the terrain are rare. The gap to the courses with moving obstacles below is
therefore caused by the moving obstacles rather than by the terrain.

\paragraph{Courses with moving obstacles:} With moving obstacles, the robot passes two thirds of the navigation sections and more than
three quarters of the dribbling sections it reaches (Fig.~\ref{fig:eval}a). Counted per encounter, the robot passes about
95\,\% of the pedestrians, both while navigating and dribbling, and more than 80\,\% of the sliding walls and moving bars, while static crossings stay above 92 \% (Fig.~\ref{fig:eval}b). A
section, however, contains several such encounters in a row, and a single contact ends the run, so that the
per-section rates are lower than the per-encounter rates. Contacts with pedestrians are the most frequent cause of a failed section, followed at about the same rate by stalls
and by contacts with sliding walls and moving bars (Fig.~\ref{fig:eval}c).

\paragraph{With and without dribbling:} Each course contains stretches that the robot walks without the ball and
stretches in which it dribbles, so the same runs compare both cases (Fig.~\ref{fig:eval}a,b). On courses with static
obstacles, sections are passed at about the same rate with and without the ball (94\,\% and 93\,\%). With moving
obstacles, the dribbling sections are passed more often than the navigation sections (78\,\% and 67\,\%), because
the sliding walls and moving bars stand only in the navigation sections. Where the same obstacle occurs in both, the
ball costs little: pedestrians are passed in 96\,\% of the encounters without the ball and in 95\,\% with it, and
blocks in 98--100\,\% in both cases.

\paragraph{Planner without its view of moving obstacles:} To test whether the planner uses its perception of moving
obstacles, we ran 85 of these courses again with that input removed at test time. Navigation sections are passed at a
somewhat lower rate, since the follower reads the moving obstacles itself and the static crossings do not depend on
them, but on the same 85 courses the share of dribbling sections passed falls from about three quarters to about a quarter, and the share of
runs that deliver at least one ball from about 70\,\% to about 20\,\%. Pedestrians are passed less often, in
dribbling 84\,\% instead of 95\,\% of the encounters, and failed sections due to pedestrian contacts and stalls both rise
sharply: without a plan that
accounts for the moving obstacles, the robot neither keeps clear of them nor keeps moving, and in dribbling, where the
robot cannot simply step aside without losing the ball, the effect is largest.

\section{Conclusions}\label{sec:conclusions}
Legged robots are evolving from systems that simply traverse terrain into versatile platforms operating in environments shared with people and moving objects, where they must also manipulate and transport objects while navigating. Although learned locomotion has made traversing rough terrain increasingly tractable, tasks such as dribbling a ball through a crowd require reasoning about both spatial geometry and temporal interactions using only onboard sensing. Here, we show that these capabilities need not rely on separate systems for different skills or obstacle types. Instead, they can be unified through a common representation of intended motion: a \textit{timed path} that can be followed by different motor skills and adapted to the motion of surrounding objects.

In this work, we present a unified control framework in which a single learned planner coordinates two legged-robot skills, \textit{navigation} and \textit{ball dribbling}, in environments containing both static and dynamic obstacles. The main contributions are as follows:

\begin{itemize}
    \item \textbf{A unified planner that generates timed paths:}
    Behaviours such as waiting for a sliding wall, yielding to a pedestrian, and slowing near a ball are encoded in the plan itself rather than in deployment-time rules. The planner acquires them by imitating a privileged teacher that selects from a hand-designed set of candidate actions (keep course, stop, sidestep, steer, speed up), so the task-specific rules reside in the teacher, not the deployed policy. \emph{Significance:} A shared planning representation lets temporal coordination emerge, reducing the need for task-specific rules at deployment and decoupling the planner from individual motor skills.

    \item \textbf{A navigation follower operating in the latent space of a motion variational autoencoder:}
    The latent action space implicitly selects the appropriate locomotion behaviour while preserving natural motion.
    \emph{Significance:} This formulation requires no explicit skill labels or gait-switching mechanism, enabling timed-path tracking without compromising motion regularity.

    \item \textbf{A dribbling policy trained on randomly generated paths:}
    The learned policy can guide the ball along arbitrary paths provided by the planner.
    \emph{Significance:} By avoiding dependence on a fixed set of predefined trajectories, the policy can operate in cluttered and dynamic environments. Consequently, a second motor skill can be integrated through the same planning interface: the planner receives an additional task input and is fine-tuned, while the form of its output is unchanged.

    \item \textbf{A class-agnostic perception pipeline based on a unified safe-velocity map:}
    Moving obstacles, irrespective of their type, are processed through a common perception pipeline and represented to the planner using a single safe-velocity map.
    \emph{Significance:} New classes of moving obstacles can be accommodated without introducing additional perception or planning modules, while the framework relies exclusively on onboard sensing.
\end{itemize}
In simulation, the proposed controller completes extended courses containing static and moving obstacles while successfully delivering balls along the planned routes. Removing information about moving obstacles from the planner reduces the share of runs that deliver at least one ball from about 70\,\% to about 20\,\%, and the share of dribbling sections passed from about three quarters to about a quarter. This ablation shows that the planner relies on its perception of moving obstacles and that the motor policies alone do not compensate for its loss.

The evaluation in randomly generated courses identifies the anticipation of moving obstacles as the main remaining limitation. Improving the motion models used to predict tracked objects is therefore a key direction for future work, followed by transferring the framework to a physical robot.
\bibliographystyle{unsrtnat}
\bibliography{navdrib_refs}

\end{document}